# One, Two, Too Many: Evaluating Spatial Object Counts in Recent Text-to-Image Diffusion Models

René Peinl[1] and Vincent Tischler[1]

[1] Hof University of Applied Sciences, Alfons-Goppel-Platz 1, 95028 Hof, Germany
rene.peinl|vincent.tischler.3@hof-university.de

**Abstract.** Object counting remains one of the weakest capabilities of text-to-image (T2I) diffusion models, yet the benchmarks used to measure it are themselves unreliable: automatic judges built on vision language models (VLMs) often miscount as soon as images contain more than about five objects, prompts are frequently ambiguous and scoring schemes award points to clearly incorrect images. We analyze five recent T2I benchmarks, document these flaws with concrete examples, and evaluate nine recent open-weight T2I models with an average age of only 3.9 months using the existing measures. We then present SITUATE+, a benchmark of 720 prompts in nine natural scenes covering 18 object types, counts from 1 to 15, spatial relations and color constraints, for which exact ground-truth images are rendered with Blender. Comparing eight judge configurations on these ground-truth images, an evaluation harness around the segmentation model SAM 3.1 reaches 93% accuracy, while the popular Qwen3 VL 8B judge reaches only 42%. Applied to the nine T2I models, even the best system answers fewer than 56% of the prompts fully correctly, with accuracy degrading sharply as object counts grow; detailed prompts and rewriting with a large language model mitigate, but do not solve, the problem. Benchmark, ground-truth data and evaluation code are made publicly available, together with a visualization for human-in-the-loop quality assurance.

## 1 Introduction

Although large language models receive most attention in public perception, text-to-image (T2I) diffusion models are also rapidly getting better and are increasingly able to create visually appealing and plausible images [1]. However, several challenges remain. Especially object counting emerges as one of the most challenging capabilities, with performance degrading rapidly as compositional complexity increases with the number of objects and their attributes [2]. Several existing benchmarks already address this issue [2–4], reliable evaluation remains an open challenge [2]. Although the current evaluation methods used show a high correlation with human judgement, it is well known that the Vision Language Models (VLMs) typically used in these automated evaluations struggle with counting themselves, as soon as the numbers go beyond five [5]. It is therefore necessary to advance the evaluation methods together with the increasing capabilities of the T2I models. We found that the claims of existing benchmarks often do not withstand an in depth evaluation of the testing methodology and therefore, results are unreliable. Qwen Image Bench [6] for example found that the “quantity” evaluation dimension, which is only one of 56 facets in their benchmark, contributes nearly zero to the inter-model variance, which could lead to the conclusion that the generation of images that contain an exact amount of specific objects is either a solved challenge, or so hard that no model masters it at all. We show that the opposite is true and there is a large spread of model capabilities if both prompts are specific, adequate and challenging and evaluation is able to detect the typical mistakes that models make.

The core contributions of our paper are the following.

1. Evaluate recent open weight image generators on several existing benchmarks (GenEval 2, Qwen Image Bench, DynEval) with focus on object counting.
2. Show problems of existing benchmarks regarding phrasing of questions and/or evaluation with their suggested measures
3. Present our own benchmark for object counting in T2I models that is challenging and differentiates much better between good and worse models than existing benchmarks
4. Present our own evaluation strategy based on SAM 3.1 that leads to more reliable results than using VLMs
5. Propose an innovative visualization for human-in-the-loop quality assurance for image generation results

The remainder of the paper is structured as follows. We first analyze existing benchmarks regarding their prompts and evaluation practices for object counting in T2I models. Then we evaluate nine recent T2I models on a quality filtered selection of prompts from the analyzed benchmarks together with their original measures and compare results with human judgement and upgraded VLM judges. We introduce our own benchmark that consists of image prompts and a ground truth image generated synthetically with Blender. We evaluate different models as judges based on our ground truth images and use the best judge (SAM3.1) with our harness to evaluate the same T2I models on our prompts. We finally conclude with some future research directions.

# 2 Counting in Recent T2I Benchmarks

**T2ICountBench** [3] uses human evaluation and therefore does not scale. It evaluates mostly 2024 models with a few from 2025 and comprises 525 prompts asking for 7 object types in 3 scenes and 3 styles, with quantities from 1 to 15. Higher numbers are generated correctly less often, with exceptions: nine is generated correctly more often than eight and ten, a pattern already observed for VLM counting and apparently related to the easier-to-remember 3×3 matrix in training data; twelve is another positive exception for some categories (over 40% for apples and watermelons vs. 7–13% for eleven and thirteen). These exceptions do not transfer across categories: for humans, nine and twelve perform exceptionally badly. Humans are generated best across all models, with 8.1 correct counts (of 1–15) on average in the home scene vs. 4.4 for flowers. Imagen 3 performs best overall, although seven models outperform it for numbers 1–5. Home scene and plain style work best; compositional rephrasing (“two rows of five apples” instead of “10 apples”) does not help.

**Qwen Image Bench** [6] is a holistic benchmark covering 56 facets, one of them quantity, but only 28 of its 1000 prompts are classified as “Quantity”, too few for a reliable evaluation of this aspect. Four of the 28 are uncheckable (“numerous”, “hundreds”), nine of the remaining 24 ask for small numbers (<6) that current models largely master, and the judge VLM (based on Qwen3 VL 32B) produces objectively wrong scores for larger numbers, so only 10 prompts are both hard and correctly evaluated in our test. The scoring errors are systematic: for “6 batteries (2+4)” only the total is checked and MOSS and Qwen Image 2.1 score even though the images do not show six batteries; for 10 hats, all six tested models produce 12 hats and three still get a point; for a basket of fruits, six fruit types are specified but the number of instances per fruit is ignored (Krea 2 scores with two apricots instead of one); and even the official evaluation gives a point for “four people’s hands” when the four hands obviously belong to two people (Qwen Image 2512, Flux 2 Pro) because the judge only counts hands; it also gives Flux 2 Pro a point for seven strawberries when the image shows eight.

**DynEval** [2] also focuses on holistic evaluation and contains three counting categories: count exact (37 prompts) goes only up to five; count approx (34 prompts) uses “numerous” as the quantity and therefore involves no counting at all; count multiple objects (40 prompts) contains nine questions that are nonsensical or ungrammatical, e.g., “A large quantity Masseur and 0 Camera” or “none one Jellyfish and 2 Antique coins”. The remaining 28 prompts from “multiple objects” are challenging and should make it into a good counting benchmark for T2I models. The DynEval fine-tunes of Qwen3 VL 2B and 4B are gated and were not accessible in the evaluation period, but like other VLMs [5] they can be expected to fail on numbers above five.

**TIIF-Bench** [7] focuses on instruction following rather than aesthetics and comprises 2,538 prompts, 235 of which involve numeracy, alone or combined with 2D/3D, color or texture, making them close to our own tests. However, numeracy results are not published separately, only within “reasoning”, “attribute+reasoning” and “relation+reasoning”, and even the “basic” questions combine quantities of up to five object classes. The authors argue that proprietary VLM judges hinder reproducibility and announced their own fine-tuned Qwen3 VL judge (the TIIF evaluator) for release “ASAP” in June 2026; by November 2026 no update had appeared, and the published code calls the OpenAI API with a key (presumably GPT-4o, which is referenced in the paper). It also exemplifies a wider problem: this July 2026 preprint, despite opening with the “rapid advancements of T2I models”, tests PixArt-α (Sep 2023), DALL-E 3 (Oct 2023) and HunyuanDiT (May 2024) but omits the leading open models Z-Image Turbo and HunyuanImage 3.0 (Nov 2025); our models average 3.9 months of age at submission.

**T2ICompBench++** [8], a small update to [9], contains 8,000 prompts, 1,000 each for numeracy, 2D/3D spatial relations, color, shape and texture, evaluated by UniDet (numeracy, object detection), BLIP-VQA (attributes) and depth maps (3D relations).

[8] proposes unifying these in a single VLM, but the prompts seem less sophisticated than SoftTIFA [4], which uses one check per aspect and the model’s internal probabilities to avoid binary yes/no scores. The prompts of [8] are a good mixture, and assigning unrealistic colors to animals and objects genuinely challenges T2I models but exposes the limits of binary judgment: ripening turns a banana gradually from greenish yellow to nearly black, so there is no agreed threshold at which it counts as brown or green.

**GenEval 2** [4], the successor of both GenEval and T2I-CompBench, has the same problem with its “black giraffe” prompt: it is unclear whether the giraffe must be a black silhouette or whether a visible pattern on black fur still counts as “black giraffe”.

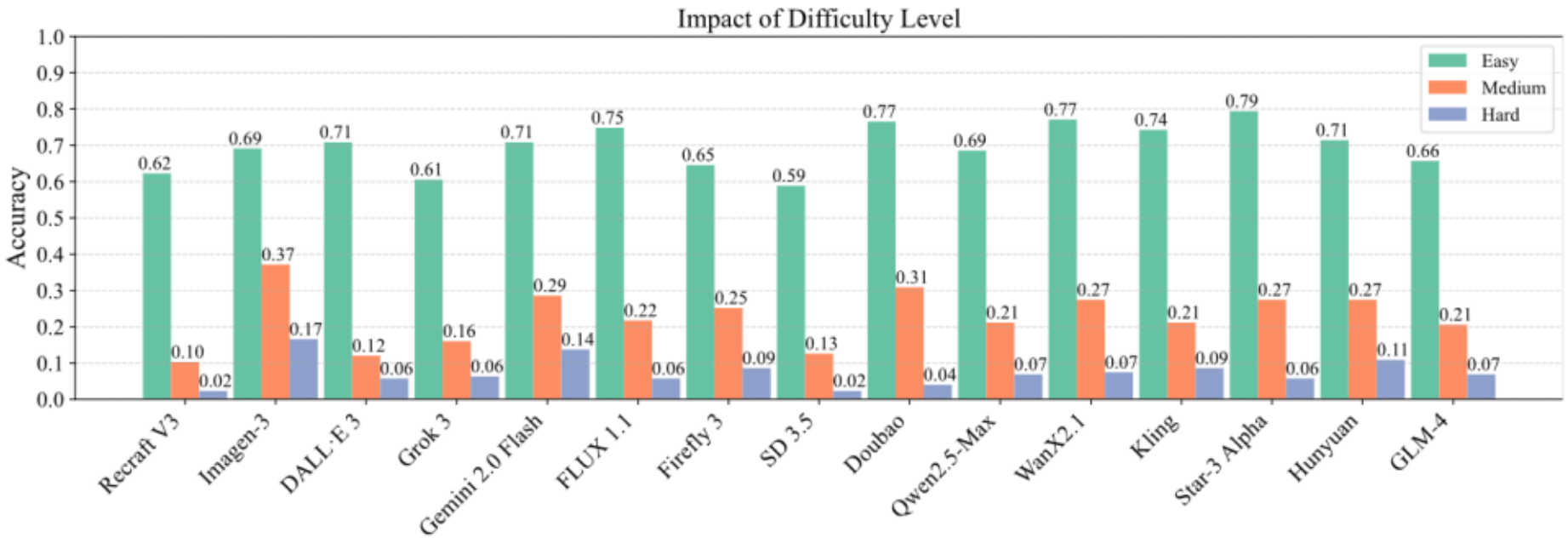

**Fig. 1.** Evaluation results from T2ICountBench [3]. Easy means 1-5, hard: 10-15

Summed up, automated evaluation of T2I results remains challenging, especially for numeracy and spatial reasoning [7], where there are substantial deviations between expert judgement and automated evaluation [8].

# 3 Model Selection and Evaluation on Existing Benchmarks

The selection of models is based on the public leaderboards from artificialanalysis.ai and arena.ai for T2I models (26.10.2026). We filter for open weight models and consider the top ten models. We reduce the candidate to those fitting into 80GB of VRAM and therefore not test Nvidia Cosmos 3 Super T2I, Hunyuan Image 3.0 and the older Flux.2 model. We keep Flux.3.klein, Qwen Image 2.1, Fibo 2.0, Ideogram 4.0, Ming Image 0.1 design, Krea 2 Turbo, HiDream O1 Image, and the older Qwen Image 2512. We further add MOSS Image SFT, which doesn’t show up on any leaderboard, but showed good results in our internal tests and is recent. The average age of the models is 3.9 months with five models that are two months old or younger and an outlier is 11 months of age that serves as an anchor to previous publications.

During our evaluation of the models on GenEval 2 with the SoftTIFA method proposed in the paper [4], we found problems in more than ten images where judgements were obviously wrong or inconsistent between models. We used the same system prompts for the judges as suggested by the paper authors [4] and evaluated with the originally used Qwen3 VL 8B. Since better VLM capabilities seem helpful for correct evaluation we also tested Qwen 3.5 9B, which can be seen as the direct successor and Qwen 3.8 27B, which is a significant upgrade with three times the parameters and more post-training. We calculated GM And AM ratings overall and the raw scores for object, attribute, count and position. For the GM score, that has the highest correlation with human ratings according to [4], the scores deviate between 5pp and 13pp between Qwen3 and Qwen3.8, with an average deviation of 9pp. This also leads to some changes in the ranking between the models.

Our results with Qwen Image 2512 show slightly worse results than Qwen Image in the GenEval 2 paper (31.1 vs 33.8) but are in a similar range if we do not apply rewriting of the prompt. In [4], rewriting changed the human evaluation from 26.8 to 35.8 for Qwen Image. In our test, the GM score jumped from 31.1 to 51.4, which might be due to a better rewriter (GLM 5.3 flash instead of GPT4o). For models with a specific open weight reprompter (e.g. Qwen Image 2.1, Flux 3), we use those. We use the rewriting prompt specified by the model creators or the one from [4], where model creators do not provide one. Qwen Image 2.1 benefits the most from rewriting, which is mostly to model collapse for short prompts. Simply adding a few adjectives to the prompt makes the resulting image much more correct, because some objects are completely missing otherwise. Ideogram was not tested without rewritten prompt, since it doesn’t produce meaningful results at all. HiDream, Qwen Image 2512 and Ming gain moderately (~15pp), Flux 3 and MOSS significantly (~30pp), whereas Krea 2 gains not even 4pp and is by far the best model without reprompting (70 vs. 52 for HiDream). Flux 3 can slightly take the lead over Krea 2 and MOSS with reprompting.

For counting the difference between the scores of different judges are astonishingly small (~0.1pp). Object creation doesn’t discriminate well between models, if we neglect the catastrophic failure of Qwen Image 2.1 without reprompt. For attributes, the spread is between 92.5 and 67.7, for count between 84.6 and 58.2. Position is a bit lower, but similar. Verb is not meaningfully testable and should be ignored.

# 4 The SITUATE+ Benchmark

We extended our SITUATE dataset [5] with eight additional scenes in order to have a basis for evaluating different judges and also added prompts based on the known groundtruth for object types, color, position and count. We distinguish 18 object types in nine scenes and use counts from one to 15. The scenes are constructed to give a natural frame for the number of objects, in contrast to some other benchmarks that ask for random combinations of big and small objects (e.g. “two refrigerators and four strawberries” in TIIF Bench or “a car in front of a mouse” in T2I-CompBench), which makes it unnecessary hard to come up with a meaningful scene, as long as the models still struggle with basic counting. Furthermore, it entangles two separate dimensions: the models’ capabilities of correct reproduction of the prompted number of objects with creative capabilities to bring objects of very different sized together into a meaningful scene. Situate+ is only concerned with the first aspect.

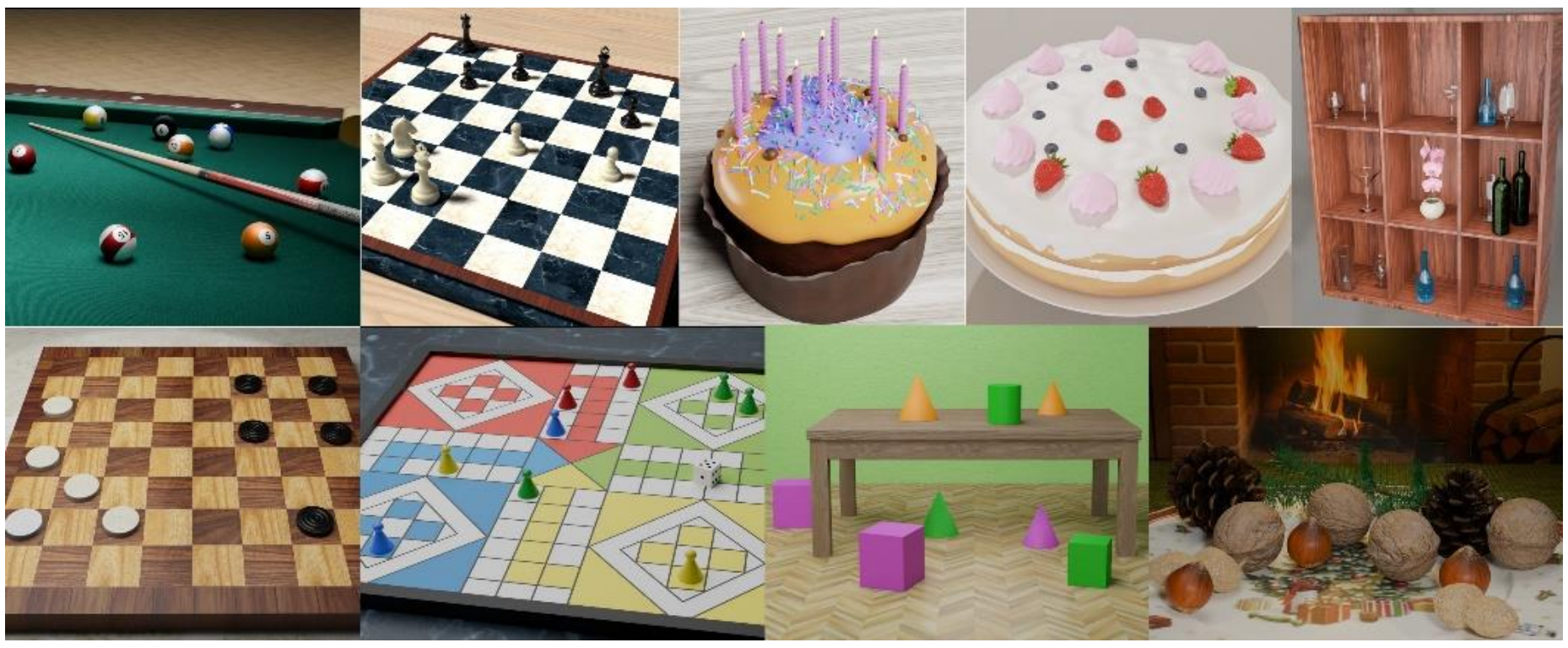

**Fig. 2.** Overview of scenes from Situate+ dataset (3D rendered images).

Besides the numerical part, we also distinguish certain positions on the image in relation to other images. This is most elaborate for the table scene with objects on, under, in front of, to the left and to the right of the table as possible positions. Similarly, for the shelf, we use the orchid in the center as a reference for the position. In the billiard scene, balls must be placed either before or behind the cue. In the board games, we ask for position on the black or white fields or in the home base in contrast to “in the game”. Color aspects do matter especially for billiard, where we also distinguish full and half balls, the table and the ludo scene. For fruit cake and nuts, the object type determines the color. We do not ask for green strawberries or blue hazelnuts as it is seen in other benchmarks (e.g. T2I-CompBench). Altogether, our dataset contains 720 items.

# 5 Measuring Numerical Prompt Adherence

Due to our experience with object counting problems in VLMs [5] and the experiences described in section 2, we tested different evaluation methods and models to get the best possible accuracy for counting and position evaluation. Our judge selection included the VLMs Qwen3 VL 8B, Qwen 3.8 27B and GLM 5.3 Flash (320B A19B), as well as the object counting specialists GroundingPi [10] and LocateAnything 3B [11] and finally the image segmentation model SAM 3.1 [12]. For GroundingPi (GP) and LocateAnything (LA) we also compared a prompt-based evaluation with direct instructions like “two blue boxes under the table” with our own harness-based evaluation that detected the objects only does counting and position determination algorithmically. SAM always uses the latter method, whereas the VLMs always use the prompt-based method. As seen in **Table 1**, SAM performs best, although Qwen3.8 is very close. Older VLMs like the popular Qwen3 VL 8B perform much worse. Interestingly, GLM 5.3 flash cannot keep up with Qwen 3.8. However, SAM is much more resource efficient.

**Table 1.** Evaluation results for judge accuracy on the Situate+ dataset.

| scence | $GP_{calc}$ | $GP_{prompt}$ | $LA_{calc}$ | $LA_{prompt}$ | Qwen3 | Qwen 3.8 | GLM | SAM |
| --- | --- | --- | --- | --- | --- | --- | --- | --- |
| overall | 65.3% | 58.1% | 62.5% | 47.2% | 41.8% | 92.8% | 81.2% | **93.2%** |
| adversarial | 37% | 0% | 68% | 67% | 88% | 86% | 88% | **97%** |
| Billiard | 68% | 38% | 30% | 33% | 45% | 93% | 79% | **99%** |
| Checkers | 94% | 90% | 80% | 65% | 40% | **100%** | 93% | **100%** |
| Chess | 71% | 53% | 61% | 31% | 44% | 69% | 66% | **83%** |
| Candles | 64% | 59% | 63% | 56% | 48% | **100%** | 60% | 99% |
| Fruitcake | 44% | 80% | 90% | 71% | 43% | 90% | 91% | **100%** |
| Ludo | 35% | 26% | 28% | 41% | 23% | **100%** | 71% | 99% |
| Nuts | 56% | 40% | 68% | 26% | 58% | **93%** | 90% | 68% |
| Shelf | 85% | 74% | 78% | 39% | 38% | **99%** | **99%** | 96% |
| Table | 71% | 64% | 66% | 63% | 40% | 93% | 83% | **96%** |

The object detection specialists also have problems, e.g. with Ludo and the fruitcake, although berries and cherries are not really seldom objects. Astonishingly, SAM struggled with peanuts in our renderings, so we thought we would have to remove that scene. However, manual tests with the AI generated images showed, that the accuracy is very high there. The other way around, despite nearly perfect results on Ludo, the T2I results of that scene were so diverse and bad, that the evaluation broke there. Our code is available publicly[1].

## 6 Evaluation Results and Discussion

Since our evaluation on GenEval2 showed clear improvements for all models, we also used reprompting across the board for our own dataset, although our prompts are already quite elaborate and much longer than “two cows and three tv sets.” **Table 2** shows the result of the T2I models. MOSS is the best model overall and delivers in all scenes close to the best result. This is due to large gains by the reprompter, that boosts results for billiard, checkers and nuts significantly and leaps the model from rank three to one. Per scene, the best model changes often with five models taking the lead somewhere.

Flux 3 (53%) and Qwen Image 2.1 (52%), which was nearly the worst model according to GenEval2, are following MOSS in close distance. Krea 2 can overtake Ideogram 4 with reprompting, although it again gains less than other models. Fibo 2.0 can pass HiDream’s score of 33% with reprompting (26.6% without) and gets close to the older Qwen Image 2512. Ming gains even more with reprompting (27% without) and sits in between Ideogram and Qwen 2512.

[1] https://gitlab.iisys.de/systemintegration/situate-diffuse-paper

**Table 2.** Evaluation results for T2I models generating the Situate+ prompts with reprompting.

| model | total | billiard | checkers | chess | candles | fruitcake | nuts | shelf | table |
|---|---|---|---|---|---|---|---|---|---|
| MOSS | **55.8%** | **50.0%** | <u>28.4%</u> | <u>17.0%</u> | **50.0%** | 53.6% | <u>63.6%</u> | <u>94.0%</u> | <u>89.5%</u> |
| Flux.3 | <u>53.2%</u> | 47.3% | **30.9%** | 8.8% | 40.9% | 59.3% | <u>63.6%</u> | 93.0% | 81.9% |
| Qwen 2.1 | 51.5% | 33.9% | 21.6% | **17.7%** | 42.7% | **61.9%** | 55.1% | **96.0%** | 83.4% |
| Krea 2 | 48.5% | 32.7% | 7.4% | 15.9% | 44.6% | <u>60.4%</u> | 50.7% | 85.3% | **90.8%** |
| Ideogram 4 | 43.8% | <u>47.7%</u> | <u>28.4%</u> | 6.0% | 25.5% | 51.3% | **71.6%** | 45.4% | 74.9% |
| Ming | 40.0% | 22.7% | 1.2% | 7.8% | 34.6% | 43.0% | 42.2% | 81.9% | 86.7% |
| Qwen2512 | 38.3% | 16.9% | 0.0% | 4.6% | <u>45.5%</u> | 26.4% | 38.2% | 87.7% | 87.3% |
| FIBO2 | 37.7% | 27.3% | 2.5% | 7.4% | 39.1% | 41.5% | 37.3% | 76.1% | 70.6% |
| HiDream O1 | 33.0% | 10.0% | 6.8% | 6.0% | 35.5% | 43.0% | 33.8% | 54.2% | 74.6% |

Chess was clearly the most challenging scene with an average of 10%. Only three models get past 15%, and Flux 3 loses compared to these with not even 9%. Checkers was nearly as bad, but MOSS, Ideogram and Flux 3 mastered around 30% of the prompts correctly. Qwen was good again but got only slightly over 20%. Shelf was the best scenes with three models around 95%. The table scene is the one with the strongest deviation from the overall ranking. Flux 3 is only the sixth best model here with 82% and Qwen 2.1 ranks fifth, whereas Krea 2 scores strong 91%, closely followed by older Qwen 2512 and Ming around 87%. Flux 3 is also worse than on average in candles, but the biggest outlier here comes from Ideogram. Ideogram was also the model with the biggest “jaggedness” in the results. If you look at ranks instead of accuracy, then Ideogram comes in at 1 and 2 but also at 7 and 9 in several scenes. It has double the standard deviation than on the ranks than the three models in front of Ideogram. MOSS is the most stable one in the ranking. Qwen 2512 is similarly jagged as Ideogram. Based on the ranks, Qwen 2.1 is even better than Flux 3 because it ranks first in three scenes and fourth in four scenes. Compared to T2ICountBench, the best evaluated model has increased especially the medium and hard scores (80.8%, 54.1%, 45.3%, cf. **Fig. 1**).

Despite our upfront evaluation of the judge model, we still did manual quality checks. The generation of good visual representations as a basis for that proved to be key for efficient control. **Fig. 3** shows an example for the nuts scene. The SAM masks are displayed, and the color discs represent the object classes, which is easier to recognize than the color of the small outlines.

Compared to GenEval2, our dataset is clearly more challenging regarding counting. One finding is that models getting better the more detailed the objects are described in the prompt. If only the number and type of object is prompted, most models struggle in reliably generating the exact count, if the number is higher than four or five. If there are 15 objects in the scene, and each single one is described in detail with color, texture, position and a small count of one to three, then the chances of correct representation are still rather high. We attribute this to the model training with emphasis on instruction following for longer prompts in general, whereas generation of an exact number of objects seems rather out of focus of the leading T2I model manufacturers. Rewriting the prompt with a capable reasoning LLM can mitigate the problem up to a certain degree.

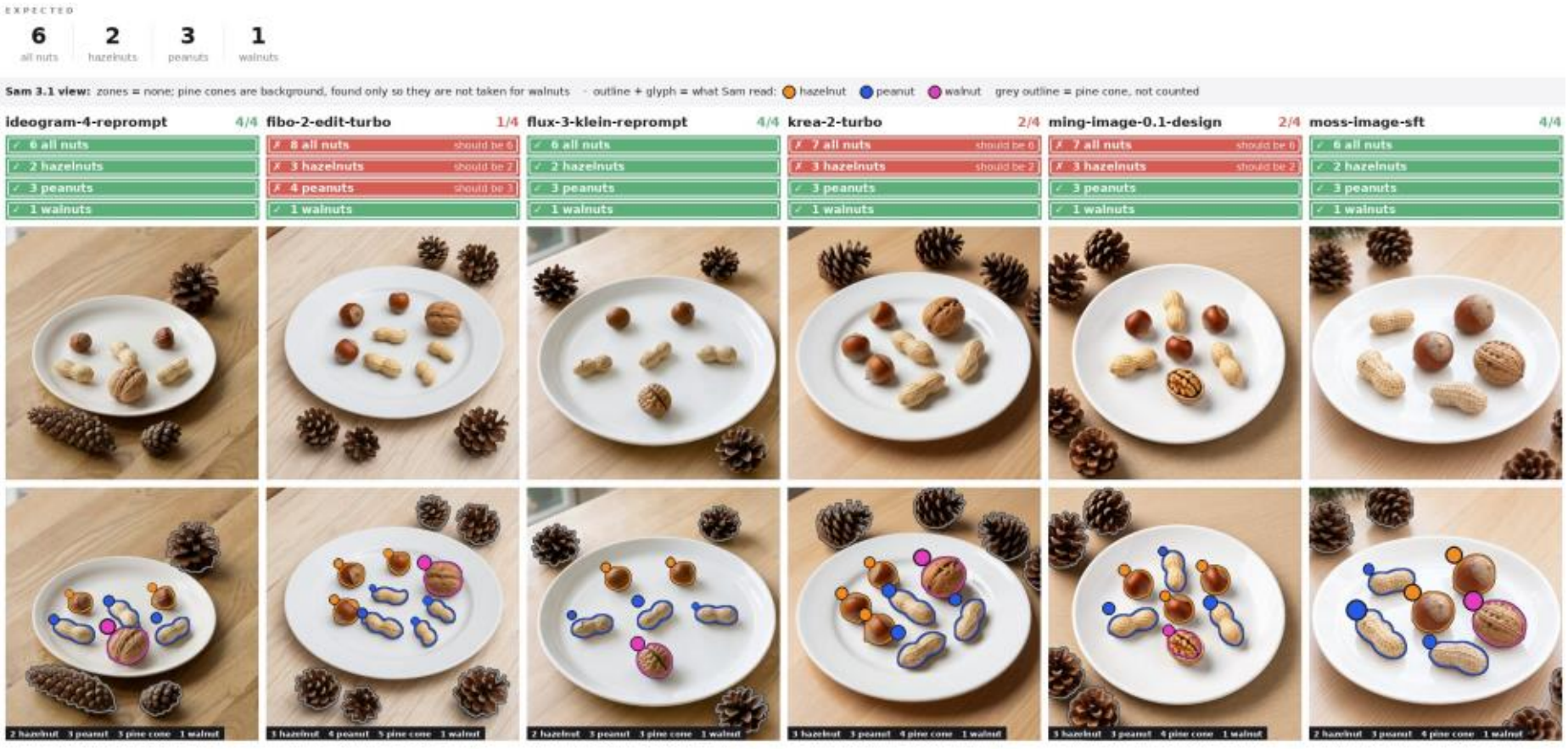

**Fig. 3.** Example for an evaluation card created automatically for human-in-the-loop checks

# 7 Limitations

Our dataset has a limited diversity compared to other benchmarks and does not test for generation of counter-factual things like giant mice and tiny elephants or green dogs and yellow bears. It specializes in evaluation of numeracy, spatial position and colors and does not test for aesthetic quality. It is therefore not a replacement for existing benchmarks but rather a valuable addition. We publish a filtered selection of prompts from other counting benchmarks that we consider a good addition to our own.

Reprompting increases the scores in general but introduces a new source of errors and furthermore increases the latency and resource requirements. Ideogram is not working at all without a reprompter because not only the JSON format, but also the object boundary boxes are required, which is nothing a human would want to do. Therefore, the complete scene composition is externalized, which is a questionable move. However, the trend points into this direction, that reprompter are increasingly required.

We tested our prompts upfront with a few iterations of diverse models and analyzed the mistakes been made and whether they are a result from an underspecified or misleading prompt or must be attributed to missing model capabilities. We tried to improve our prompts to be exact, specific and unambiguous, which is in stark contrast to some other benchmarks who seem to increase difficulty on purpose by using prompts that are hard to interpret even by humans (e.g. “Two cameras capture four cats”: is camera referring to the image perspective, or should cameras be included in the image? [7]). We believe a minimal form of prompt engineering should be given to test the real model capabilities, and we tried to prompt in favor of the models, not to make things harder.

For practicability reasons for our evaluation but also for the usage of the models in everyday scenarios, we only evaluated the distilled versions of the models, that use between 4 and 12 steps instead of 40 to 50. In some cases, there are no other versions available. Most distilled versions are directly offered by the manufacturers themselves. Sometimes, we had to use third-party offerings like the Qwen Image 2512 Lightning

LoRA adapter. In these cases, we used the most downloaded one from Huggingface. Flux 3 klein is already the distilled version and the full version is not openly available.

## 8 Conclusion and Outlook

We showed numerous flaws and shortcomings in existing benchmarks for the evaluation of T2I models regarding object counting, position and color. These result partly from problems with prompts and partly from weaknesses of the evaluation method. We consider testing based on single attributes of the prompt as current best practice, but a purely automated generation of these probes still leads to strange results sometimes and smaller and/or older VLMs struggle with correct recognition of the number of objects [5]. We therefore plead for using specialized models like SAM3.1 to detect the objects and a harness around it to correctly determine positions in relation to each other. This limits possible diversity of prompts but increases accuracy significantly. It can be complemented with a VLM-based evaluation of other aspects, as T2I-CompBench has done it before. The move from this ensemble of specialized models towards a unified VLM evaluation as shown in T2I-CompBench++ is a step into the wrong direction from our perspective. We evaluated nine recent T2I models on our challenging benchmark and showed progress on the one hand, but remaining shortcomings on the other hand.

Future work could include the inclusion of recent developments like SAM3-I [13] that claims to directly discover concepts with complex prompts, so that we don’t need a manual decomposition. We also plan to analyze whether finetuning on our synthetic data will increase the accuracy in the other benchmarks.

**Acknowledgments.** This work was conducted as part of the project M4-SKI funded by the European Union Fund for Regional Development (EFRD).

## References

1. Zhang, Y., Chen, Z., Cheng, C.-H., Ruan, W., Huang, X., Zhao, D., Flynn, D., Khastgir, S., Zhao, X.: Trustworthy text-to-image diffusion models: A timely and focused survey. Information Fusion. 104264 (2026).
2. Marjit, S., Baiju, D., Shikarkhane, A., Sakthieswaran, A., Paul, S., Chakraborty, A.: DynEval: Holistic Evaluations of T2I Generative Models in the Wild. In: Favaro, P., Kukelova, Z., Maki, A., Rohrbach, A., Schindler, K., and Tombari, F. (eds.) Computer Vision – ECCV 2026. pp. 417–435. Springer Nature Switzerland, Cham (2026).
3. Guo, X., Huo, J., Liang, Y., Shi, Z., Song, Z., Zhang, J., Zhuang, Z.: Text-to-Image Diffusion Models Cannot Count, and Prompt Refinement Cannot Help, http://arxiv.org/abs/2503.06884, (2026).
4. Kamath, A., Chang, K.-W., Krishna, R., Zettlemoyer, L., Hu, Y., Ghazvininejad, M.: GenEval 2: Addressing Benchmark Drift in Text-to-Image Evaluation, http://arxiv.org/abs/2512.16853, (2025).

5. Peinl, R., Tischler, V., Schröder, P., Groth, C.: SITUATE - Synthetic Object Counting Dataset for VLM training. In: 21st International Conference on Computer Vision Theory and Applications (VISAPP26). arXiv, Marbella, Spain (2026).
6. Li, N., Hu, G., Qiao, W., Ba, Y., Hong, Q., Shen, S., Wang, J., Zhou, F., Kang, J., Shang, X.: Qwen Image Bench: From generation to creation in T2I evaluation. In: 2026 Conf. on Empirical Methods in Natural Language Processing (2026).
7. Wei, X., Zhang, J., Wang, Z., Wei, H., Guo, Z., Li, B., Zhang, L.: TIIF-Bench: How Does Your T2I Model Follow Your Instructions? In: Favaro, P., Kukelova, Z., Maki, A., Rohrbach, A., Schindler, K., and Tombari, F. (eds.) Computer Vision – ECCV 2026. pp. 232–250. Springer Nature Switzerland, Cham (2026).
8. Huang, K., Duan, C., Sun, K., Xie, E., Li, Z., Liu, X.: T2i-compbench++: An enhanced and comprehensive benchmark for compositional text-to-image generation. IEEE Transactions on Pattern Analysis and Machine Intelligence. 47, 3563–3579 (2025).
9. Huang, K., Sun, K., Xie, E., Li, Z., Liu, X.: T2i-compbench: A comprehensive benchmark for open-world compositional text-to-image generation. Advances in Neural Information Processing Systems. 36, 78723–78747 (2023).
10. Yu, Q., Fan, L., Chen, B., Liang, J., Ding, X., Chen, Y., Song, Z., Wang, Y., Zou, Y., Wang, K., Chen, T., Song, W., Zhou, B., Li, M., Huang, S., Ye, Y., Jiang, C., Wei, W., Wu, R., Zhang, H., Ge, Y., Zhou, S., Liu, S., Liu, X., Luo, P., Huang, S.: GroundingPI: A Grounding Foundation Model towards Physical Intelligence with Visual Primitives, http://arxiv.org/abs/2609.39601, (2026).
11. Wang, S., Liu, S., Kuang, Y., Wei, X., Liu, Y., Li, Z., Man, Y., Chen, G., Tao, A., Liu, G., Kautz, J., Zhang, L., Yu, Z.: LocateAnything: Fast and High-Quality Vision-Language Grounding with Parallel Box Decoding. In: Favaro, P., Kukelova, Z., Maki, A., Rohrbach, A., Schindler, K., and Tombari, F. (eds.) Computer Vision – ECCV 2026. pp. 336–357. Springer Nature Switzerland, Cham (2026).
12. Carion, N., Gustafson, L., Hu, Y.-T., Debnath, S., Hu, R., Suris Coll-Vinent, D., Ryali, C., Alwala, K.V., Khedr, H., Huang, A.: Sam 3: Segment anything with concepts. In: Int. Conf. on learning representations. (2026).
13. Jingjing, L.I., Feng, Y., Guo, Y., Huang, J., Ji, W., Bi, Q., Piao, Y., Zhang, M., Zhao, X., Chen, Q.: SAM3-I: Segment Anything with Instructions. In: 64th Annual Meeting of the Association for Computational Linguistics (2026).

# Appendix – further numbers and examples.

**Table 3.** SoftTIFA scores for GenEval 2 evaluation of recent T2I models. r indicates repropmpt

| model \ score | GM | GM | GM | AM | AM | AM |
|---|---|---|---|---|---|---|
| judge | Q3VL | Q3.5 | Q3.8 | Q3VL | Q3.5 | Q3.8 |
| Flux 3 $_r$ | 69.0 | 78.7 | 75.1 | 91.01 | 89.67 | 88.57 |
| Krea 2 $_r$ | 69.0 | 78.2 | 73.8 | 90.22 | 88.31 | 87.56 |
| MOSS $_r$ | 68.5 | 77.2 | 74.1 | 90.57 | 88.77 | 88.26 |
| Ideogram 4 $_r$ | 61.2 | 72.8 | 69.4 | 87.35 | 85.64 | 84.36 |
| HiDream O1 $_r$ | 56.1 | 69.2 | 63.8 | 87.01 | 85.15 | 84.31 |
| Qwen 2512 $_r$ | 51.4 | 67.8 | 60.1 | 85.14 | 84.08 | 82.61 |
| Ming $_r$ | 50.4 | 63.9 | 60.6 | 85.92 | 84.45 | 83.62 |
| Qwen 2.1 $_r$ | 48.3 | 63.9 | 56.5 | 84.24 | 83.12 | 81.19 |
| Fibo 2.0 $_r$ | 45.5 | 59.3 | 57.1 | 83.96 | 82.69 | 81.37 |
| Krea 2 | 61.3 | 73.0 | 70.0 | 88.96 | 87.24 | 86.63 |
| HiDream O1 | 42.3 | 59.5 | 52.2 | 81.81 | 80.43 | 79.26 |
| MOSS | 34.4 | 48.2 | 44.1 | 77.7 | 76.34 | 75.21 |
| Ming | 34.0 | 49.6 | 46.4 | 79.89 | 78.44 | 77.57 |
| Fibo 2.0 | 32.7 | 49.2 | 44.4 | 77.76 | 76.57 | 73.86 |
| Flux 3 | 31.7 | 48.1 | 42.6 | 76.62 | 76.09 | 74.22 |
| Qwen 2512 | 31.1 | 50.3 | 43.8 | 78.25 | 77.41 | 76.16 |
| Qwen 2.1 | 6.6 | 14.5 | 11.8 | 52.61 | 53.02 | 51.71 |

**Fig. 4.** Degradation of accuracy from low to high numbers of objects

| model | 2 | 3 | 4 | 5 | 6 | 7 | 8 | 9 | 10 | 11 | 12 | 13 | 14 | 15 |
|---|---|---|---|---|---|---|---|---|---|---|---|---|---|---|
| MOSS | 90.9% | 85.1% | 74.9% | 72.4% | 58.2% | 58.5% | 53.8% | 52.1% | 47.8% | 45.4% | 52.3% | 39.7% | 49.0% | 40.0% |
| Flux.3 | 85.9% | 82.8% | 72.8% | 68.4% | 65.9% | 55.0% | 52.9% | 47.8% | 51.3% | 42.0% | 40.0% | 36.8% | 38.9% | 37.9% |
| Qwen 2.1 | 84.6% | 77.9% | 78.0% | 70.9% | 65.5% | 47.8% | 53.7% | 47.2% | 40.2% | 37.4% | 39.7% | 36.7% | 39.0% | 31.7% |
| Krea 2 | 88.5% | 81.9% | 77.0% | 58.7% | 50.2% | 52.4% | 49.9% | 44.1% | 45.2% | 35.7% | 39.8% | 34.1% | 28.8% | 30.4% |
| Ideogram 4 | 82.0% | 69.4% | 65.5% | 49.6% | 50.0% | 51.3% | 38.1% | 45.5% | 44.6% | 35.6% | 34.7% | 29.9% | 31.7% | 28.1% |
| Ming | 86.1% | 71.6% | 64.4% | 45.9% | 39.0% | 41.9% | 40.3% | 31.0% | 29.4% | 27.0% | 34.5% | 29.4% | 29.0% | 29.9% |
| Qwen 2512 | 73.5% | 66.1% | 51.9% | 43.5% | 43.2% | 42.8% | 37.8% | 37.5% | 39.8% | 30.8% | 28.7% | 26.0% | 25.1% | 25.7% |
| FIBO 2 | 85.1% | 62.1% | 58.6% | 42.4% | 41.4% | 35.7% | 30.8% | 32.2% | 33.3% | 33.1% | 33.6% | 23.6% | 24.7% | 24.1% |
| HiDream O1 | 77.9% | 63.4% | 48.3% | 36.6% | 37.8% | 32.8% | 30.1% | 33.4% | 30.6% | 27.5% | 21.9% | 19.7% | 20.9% | 21.1% |
| Average | 83.8% | 73.4% | 65.7% | 54.3% | 50.1% | 46.5% | 43.0% | 41.2% | 40.2% | 35.0% | 36.1% | 30.7% | 31.9% | 29.9% |
| Delta to previous | | -10.5% | -7.7% | -11.4% | -4.1% | -3.7% | -3.4% | -1.8% | -1.0% | -5.3% | 1.2% | -5.5% | 1.2% | -2.0% |

**Table 4.** Comparison of SITUATE+ to other T2I benchmarks and their limitations

| Benchmark (type) | Counting prompts | Judge | Metric | Main critique |
|---|---|---|---|---|
| T2ICount-Bench [3] - dedicated counting | 525<br>7 obj. types<br>x 3 scenes<br>x 3 styles, counts 1-15 | Human evaluation | Number accuracy (easy/medium/hard) | Human judging does not scale; largely 2024 models |
| Qwen Image Bench [6] - holistic, 56 facets | 28 of 1000 prompts on quantity;<br>4 uncheckable, 9 with counts below 6 | Own VLM (Qwen3 VL 32B) | Binary per-facet scoring | Judge miscounts larger numbers; partial criteria (totals only); wrong counts rewarded |
| DynEval [2] - holistic, in the wild | 111 prompts: exact (37, counts to 5), approxim. (34, numerous), multiple (40, 9 malformed) | Finetuned Qwen3 VL 2B/4B (gated, inaccessible) | Not specified for counting | Exact counts too easy; numerous unverifiable; broken prompts |
| TIIF-Bench [7] instruction following | 235 of 2538 numeracy-related; up to 5 object classes per prompt | Own fine-tuned VLM announced but not released | None published per numeracy | Numeracy results not separable; judge not reproducible; 2023/24 models |
| T2I-Comp-Bench++ [8] - compositional | 1000 prompts each for numeracy, 2D/3D spatial, color, shape, texture | Ensemble: UniDet, BLIP-VQA, depth map | Category-specific checks | Gradable attributes judged binary (brown banana) |
| GenEval 2 [4] - holistic, targets benchmark drift | Count as one dimension beside object, attribute, position, verb | Qwen3 VL 8B, system prompts published | SoftTIFA soft scores (GM/AM) | Judge version shifts GM by 5–13 pp; ambiguous attributes; verb untestable |
| SITUATE+ (this work) dedicated counting, position, color | 720 prompts,<br>9 scenes,<br>18 object types, counts 1-15, natural scenes | 8 configurations compared; best: SAM 3.1 + harness | Per-item accuracy (count, position, color) | some cylinders are not correctly recognized |